\documentclass[authoryear]{1011ai}

\usepackage{tabularx,longtable,array}
\usepackage{wrapfig,needspace}
\usepackage{float,marvosym}
\graphicspath{{figures/}}

\newcommand{\act}{\texttt{act}}

\newcolumntype{Y}{>{\raggedright\arraybackslash}X}
\AtBeginDocument{\setlength{\LTcapwidth}{\linewidth}}

\definecolor{resultneutral}{RGB}{245,246,248}
\definecolor{hybridfill}{RGB}{244,239,250}
\definecolor{zeroshotfill}{RGB}{235,243,252}
\definecolor{oneshotfill}{RGB}{255,243,226}
\definecolor{resultblue}{RGB}{34,67,124}
\definecolor{resultorange}{RGB}{142,79,26}
\definecolor{resultrule}{RGB}{163,174,189}

\let\mxiOriginalSection\section
\renewcommand{\section}{\Needspace{6\baselineskip}\mxiOriginalSection}
\let\mxiOriginalSubsection\subsection
\renewcommand{\subsection}{\Needspace{6\baselineskip}\mxiOriginalSubsection}

\title{MXI-RoboICL: Geometry-Aware Embodied In-Context Learning}

\author[1,2,*]{Yicheng Sun}
\author[2,*]{Fangcheng Liu}
\author[1,\ensuremath{\dagger}]{Dejie Yang}
\author[1,3]{Yihan Xu}
\author[1]{Youyin Wang}
\author[1]{Xibo Ding}
\author[1]{Libo  Long}
\author[1]{Changxin He}
\author[1,2]{Hongyi Yang}
\author[1,2]{Rui Hu}
\author[1]{Chenhao Wang}
\author[3]{Yeqing Shen}
\author[4]{Anda Cheng}
\author[2,\ensuremath{\ddagger}]{Yehui Tang}
\author[1]{Lin Ma}
\author[1,2]{Chao  Yang}

\affiliation[1]{1011.ai}
\affiliation[2]{Peking University}
\affiliation[3]{Tsinghua University}
\affiliation[4]{Chinese Academy of Sciences}

\contribution[*]{Equal contribution}
\contribution[\dag]{Project Leader}
\contribution[\ensuremath{\ddagger}]{Corresponding author}

\abstract{Learning manipulation from a single visual demonstration requires relating the demonstrated actions to the robot and camera configuration in a new scene. Changes in viewpoint and gripper pose make this correspondence difficult to infer from RGB images alone. We present MXI-RoboICL, an embodied in-context learning framework with a frozen vision-language model. Within a 24-transition budget, it allocates 18 slots to sampled demonstration transitions and up to six slots to interactions from the current episode. The policy pairs each wrist image with its capture-time camera pose and robot state, and overlays the grasp center and inner finger-pad edges on wrist views. It also receives the 3D grasp center, the projected pixel coordinates, and the pad separation. Across 34 core RoboDojo tasks, the core static specification has a median length of 7,018 characters, 64.7--84.5\% shorter than the four baseline medians. With GPT-6 Astra, MXI-RoboICL scores 75.93 on these 34 one-shot tasks (597 scored layouts), the highest four-category mean among the eight systems compared. Including eight zero-shot Open tasks, the five-category mean is 75.37 across 42 tasks.}

\code{https://github.com/MXITeam/MXI-RoboICL}
\project{https://mxiteam.github.io/MXI-RoboICL/}

\hypersetup{pdftitle={MXI-RoboICL: Geometry-Aware Embodied In-Context Learning}}

\usepackage{multirow}

\begin{document}
\raggedbottom

\maketitle

\begin{figure}[t]
\centering\includegraphics[width=\linewidth]{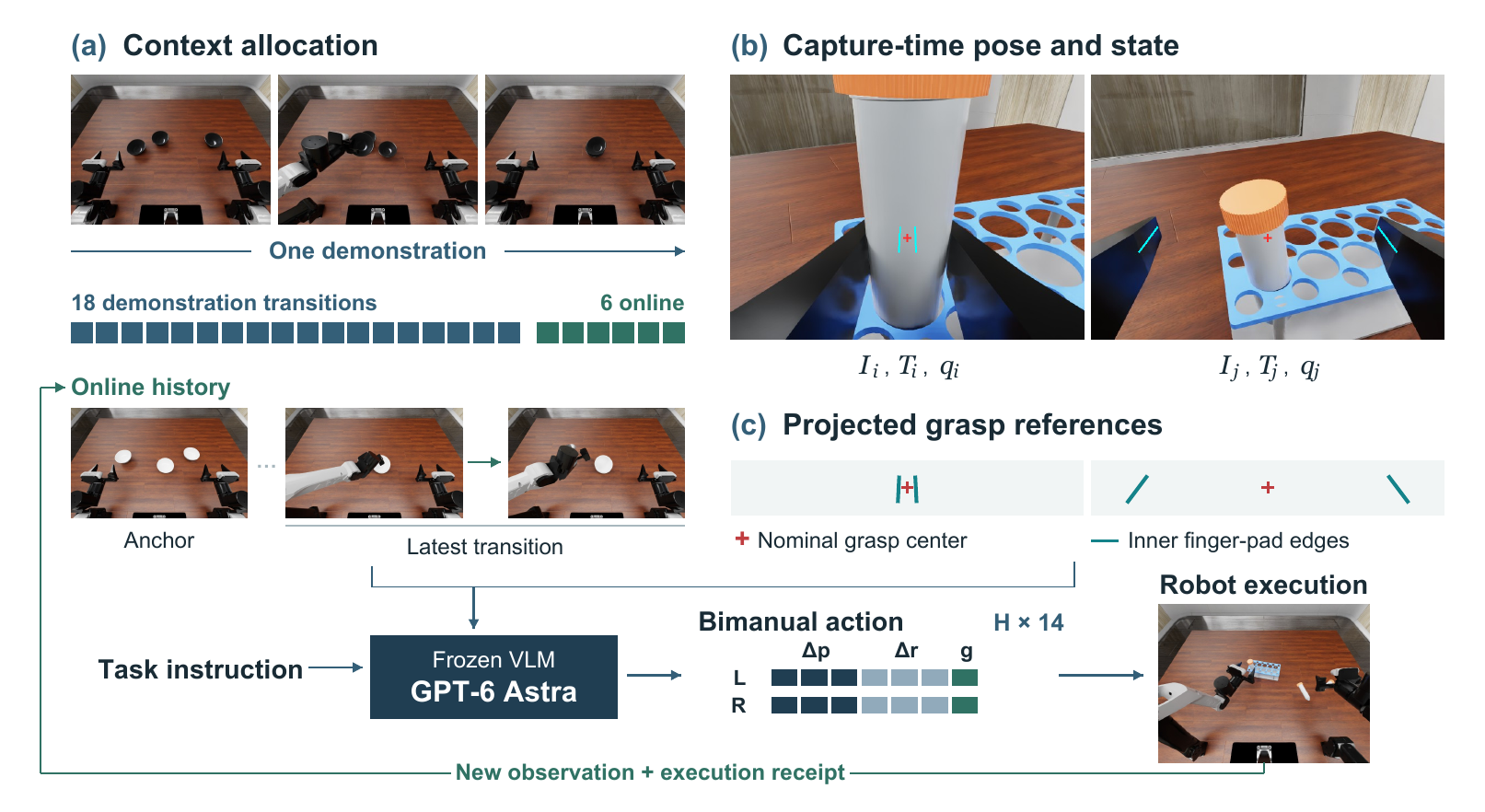}
\caption{\textbf{MXI-RoboICL.} (a)~Of 24 transition slots, MXI allocates 18 to a single demonstration and up to six to online history. (b)~Each wrist image $I_t$ carries its capture-time camera pose $T_t$ and robot state $q_t$. (c)~The strips show the nominal grasp center and inner finger-pad edges on the same pixel scale. The frozen VLM predicts $H$ bimanual action rows. The next decision uses the new observation and execution receipt. Panel~(a) shows Stack Bowls. The wrist and execution views show Insert Tubes.}
\label{fig:architecture}
\end{figure}

\section{Introduction}\label{sec:intro}
A visual demonstration provides an example of task execution, but the robot must adapt the demonstrated actions to a new scene. RoboICL shows that a frozen vision-language model (VLM) can predict numerical bimanual action chunks from demonstrations and execution history through an observation--action--receipt interface~\citep{liu2026roboiclreportbase}. The input representation must therefore preserve the demonstrated task sequence while relating past and current views to the robot and camera configuration.

Three input designs matter in this setting. \emph{Context allocation} determines how much of a multi-stage demonstration remains available alongside online history: increasing one reduces the other under a fixed budget. \emph{Moving wrist cameras} make the interpretation of earlier images depend on their capture-time poses, which differ from the current pose as the arm moves. \emph{Grasp geometry} introduces a further offset: the action interface controls a distal wrist link, while alignment and insertion depend on the space between the finger pads.

\begin{samepage}
We introduce MXI-RoboICL, which combines task progression with observation-bound robot geometry for frozen-VLM control. Using RGB images, robot kinematics, and camera calibration, it extends the RoboICL observation--action--receipt interface~\citep{liu2026roboiclreportbase} with three input designs (Figure~\ref{fig:architecture}):
\begin{enumerate}
\interlinepenalty=10000
\item {\bfseries Demonstration-focused context allocation.} 
We shift a fixed 24-transition one-shot budget from 12/12 to 18 expert and 6 online transitions, capturing finer-grained details and intermediate transition steps within the demonstration while retaining temporal anchors and recent execution receipts.
\item {\bfseries Observation-bound camera geometry.} Wrist images in both demonstrations and live rollouts are paired with their capture-time camera extrinsics and robot states.
\item {\bfseries Visual and numerical grasp references.} We mark the grasp center and inner finger-pad edges in wrist images and supply their pixel coordinates, the 3D grasp center, and the pad separation.
\end{enumerate}
\end{samepage}

We evaluate MXI-RoboICL on 34 core RoboDojo tasks in Generalization, Precision, Long-Horizon, and Memory, using 597 scored layouts in total. Its category-balanced mean is 75.93, the highest among the eight compared systems; including Open gives 75.37 across 42 tasks. On the 22 non-Open tasks shared with the original RoboICL Report, the three-category mean increases from 50.88 to 80.58 (+29.71 points), including a 33.60-point gain in Precision and five 100.00 task means in Memory (98.15 category mean). We then examine the input designs, optional triangulation and route tools, and demonstration choice. Execution traces show how object support, localization queries, and recovery timing relate to the observed outcomes.

\section{Related Work}\label{sec:baseline}
\paragraph{In-context learning for robotic control.}
Inference-time conditioning enables large language and vision-language models to adapt to new tasks without gradient updates~\citep{brown2020fewshot,tsimpoukelli2021frozen,alayrac2022flamingo}. In robotics, prior demonstration-conditioned policies---spanning one-shot imitation learning, ICRT, Instant Policy, and RICL---typically acquire in-context adaptation through specialized policy pretraining or trajectory fine-tuning~\citep{duan2017oneshot,fu2024icrt,vosylius2024instant,sridhar2025ricl}. Keypoint- and pose-based approaches such as KAT and RoboPrompt instead extract intermediate visual keypoints or estimated object poses to bridge demonstrations and execution~\citep{dipalo2024kat,yin2025roboprompt}. More recently, RoboICL showed that a frozen general-purpose VLM can directly output bimanual action chunks when demonstrations and rollouts share an observation--action--receipt grammar~\citep{liu2026roboiclreportbase}. Building on this interface, MXI-RoboICL changes how context slots are allocated and adds observation-bound robot geometry.

\paragraph{Weight adaptation, skill libraries, and context memory.}
RT-2, OpenVLA, and RoboAgent learn robot policies through weight updates~\citep{brohan2023rt2,kim2024openvla,bharadhwaj2023roboagent}, while EmbodiedEvo builds persistent code and skills across episodes~\citep{li2026embodiedevo}. In our setting, adaptation happens entirely in context while policy weights and action primitives stay fixed.

\paragraph{Visual and geometric grounding.}
Visual grounding methods use several representations: Set-of-Mark overlays segmented region indices~\citep{yang2023setofmark}, ReKep formulates tasks through 3D keypoint constraints~\citep{huang2024rekep}, and VoxPoser constructs 3D value maps from depth observations~\citep{huang2023voxposer}. Camera parameters have also been supplied directly to multimodal action predictors~\citep{zhou2026directcontrol}. Without object segmentation or scene depth, we pair wrist images with capture-time poses and projected gripper landmarks derived from robot kinematics and calibration, and test an optional triangulation tool when explicit 3D scene points are needed.

\paragraph{Code-generating and tool-augmented robot agents.}
A parallel line of research uses language models to compose high-level plans or executable robot programs, including SayCan, Code as Policies, and agent-as-policy frameworks~\citep{ahn2022saycan,liang2023code,jia2026agent}, often paired with iterative feedback loops~\citep{yao2023react,shinn2023reflexion} or specialized manipulation tool harnesses such as GPT-Policy and HexaShell~\citep{cheng2026gptpolicy,hexashell2026}. MXI-RoboICL directly predicts numerical bimanual action chunks, with optional localization and route-assistance tools evaluated as modular extensions.

\section{Method}\label{sec:geometry}
MXI-RoboICL organizes task progression and robot-relative geometry in a shared observation format for demonstrations and online execution (Figure~\ref{fig:architecture}).

\paragraph{Closed-loop policy formulation.}
Let $\ell$ denote the task instruction, $\mathcal D_J$ the retained expert transitions from a demonstration, and $\mathcal M_{t,B}$ the bounded online interaction memory at decision round $t$. Each observation $o_t=(I_t,q_t,G_t)$ bundles multi-camera RGB images $I_t$ with proprioceptive robot state $q_t$ and capture-time geometric metadata $G_t$. At round $t$, the policy serializes context and samples a bimanual action chunk:
\begin{equation}
\begin{aligned}
Q_t &= \operatorname{Serialize}(\ell,\mathcal D_J,\mathcal M_{t,B},o_t),\\
A_t &\sim \pi_\theta(\,\cdot\mid Q_t),
\qquad A_t\in\mathbb R^{H\times14},
\end{aligned}
\label{eq:policy_loop}
\end{equation}
with model parameters $\theta$ held frozen. Each row of $A_t$ specifies world-aligned 3D translation and rotation-vector increments at each arm's wrist-link origin together with an absolute gripper target. Bimanual action chunks are executed through the \act{} interface: deterministic control code validates workspace and step limits, solves inverse kinematics, and executes the longest admissible prefix ($k\le H$). The controller returns an execution receipt summarizing the realized motion and any interruption, which enters $\mathcal M_{t+1,B}$ alongside the new observation for the next decision.

We build on RoboICL's transition format, temporal anchors, and execution receipts~\citep{liu2026roboiclreportbase}.

\subsection{Demonstration-focused context allocation}
A fixed transition budget trades demonstration coverage against online history. MXI-RoboICL assigns more slots to the demonstration to sample grasp, insertion, and ordering stages more densely.

Let $J$ denote the number of retained action segments per demonstration and $B$ the online interaction budget. Because each transition contributes a before-action and after-action three-camera triptych, $K$ demonstrations give the following maximum endpoint count before deduplication:
\begin{equation}
N_{\mathrm{end}}^{\max}=2KJ+2B.
\label{eq:context_budget}
\end{equation}
For one-shot control ($K=1$), MXI-RoboICL reallocates the fixed 24-transition budget from $J/B=12/12$ to $18/6$ (Figure~\ref{fig:architecture}), keeping the same 48-triptych ceiling before deduplication (with initial and current observations kept outside the budget). Demonstration windows are sampled uniformly across time, while online memory keeps temporal anchors, gap markers, and the most recent executed segment.

\subsection{Observation-bound camera geometry}
A wrist camera moves with the end-effector, so earlier images and the current image generally have different extrinsics. Applying the current camera pose to an earlier image uses the wrong coordinate transform. MXI-RoboICL stores the capture-time camera extrinsics and robot state with each retained demonstration or live observation.

\paragraph{Projecting robot kinematics into RGB views.}
Under a calibrated pinhole camera model~\citep[Chapter~6]{hartley2004multiview}, any fixed robot-link point $\mathbf d^L$ transforms into the environment frame $E$ and projects into the capture-time camera frame $C$ via
\begin{equation}
\mathbf p^E_t=\mathbf t^E_{L,t}+\mathbf R^E_{L,t}\mathbf d^L,
\label{eq:robot_point}
\end{equation}
\begin{equation}
\begin{aligned}
\mathbf x^{\mathrm{cv}}_t
  &=\mathbf D(\mathbf R^E_{C,t})^\top
    (\mathbf p^E_t-\mathbf t^E_{C,t}),\\
\lambda_t\begin{bmatrix}u_t&v_t&1\end{bmatrix}^{\!\top}
  &=\mathbf K_C\mathbf x^{\mathrm{cv}}_t,
  \qquad \lambda_t=(\mathbf x^{\mathrm{cv}}_t)_z>0,
\end{aligned}
\label{eq:projection}
\end{equation}
where $\mathbf K_C$ is the camera intrinsic matrix and $\mathbf D=\operatorname{diag}(1,-1,-1)$ converts OpenUSD camera axes (right--up--backward) to standard right--down--forward vision coordinates.\footnote{See the \href{https://openusd.org/dev/api/class_usd_geom_camera.html}{OpenUSD camera specification}.} We project points in front of the camera and check whether their pixel coordinates fall inside the image. Resizing and horizontal triptych offsets follow Appendix~\ref{app:geometry}. Camera intrinsics are declared once per episode, while moving-camera poses stay attached to their source observations (see Appendix~\ref{app:wrist_validation} for the simulator check of the wrist-camera transform).

\subsection{Projected grasp references and compact geometry}
Knowing camera poses alone does not expose the kinematic offset $\mathbf d^L$ separating the wrist-link action origin from the physical grasp center between the finger pads. Without an explicit visual anchor, a frozen VLM must map pixel offsets in a tilted wrist view onto world-aligned translation increments defined at the wrist link.

\begin{figure}[t]
\centering\includegraphics[width=\linewidth]{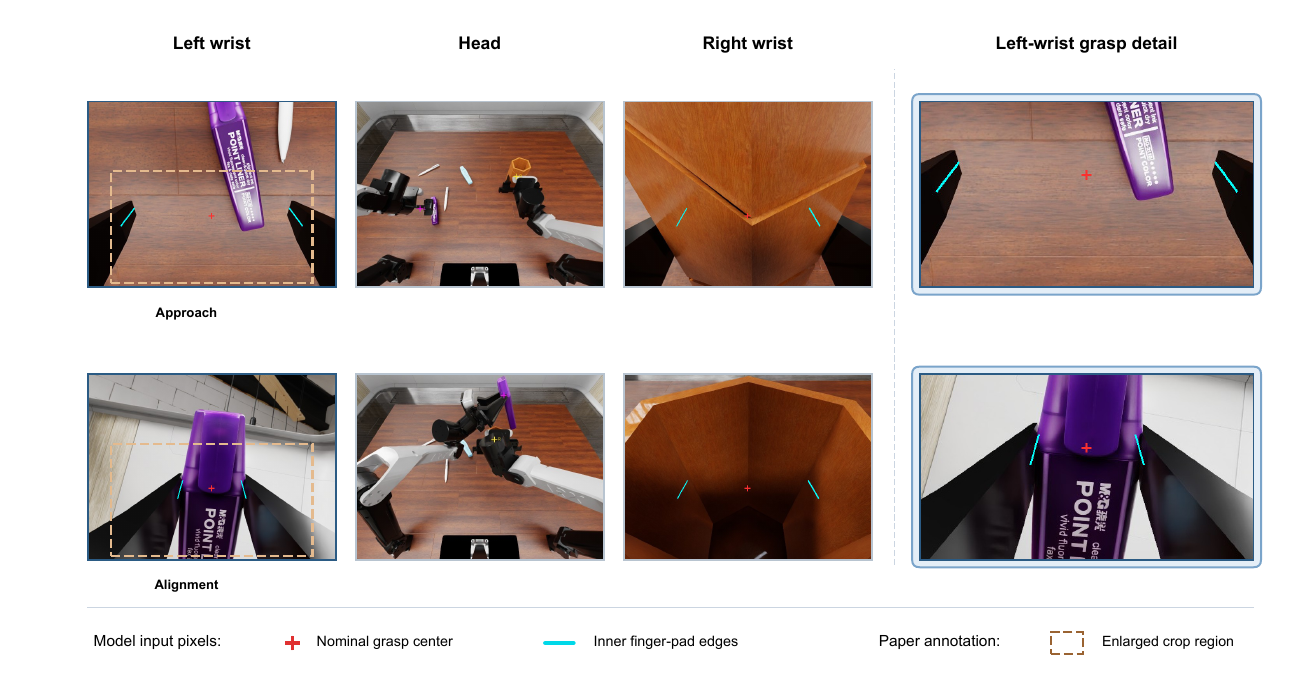}
\caption{\textbf{Projected grasp references in model inputs.} Three-camera triptychs from Fill Pen Holder L1 at observations 87 and 266 (wrist-and-head projection rollout). Red crosses and cyan segments mark the grasp center and inner finger-pad edges in wrist views; magenta and yellow marks in the head view illustrate the optional head-projection extension. The rightmost column enlarges the dashed left-wrist crop.}
\label{fig:model_input_views}
\end{figure}

We project a red cross at the nominal grasp center and cyan line segments along the inner finger-pad edges in each wrist image. Numerical fields supply the grasp center's 3D and pixel coordinates, the pixel endpoints of the pad edges, and the pad separation, giving the policy visual and numerical references for target alignment and clearance from kinematics and calibration alone. Demonstration and live observations share the same rendering and coordinate conventions (Figure~\ref{fig:model_input_views}). In both, finger-pad positions are computed from the previous normalized gripper command and clipped to URDF joint limits rather than measured directly. An optional variant also projects grasp centers into the head-camera view.

\subsection{Optional localization and motion assistance}
To study whether explicit 3D scene localization or trajectory planning complements the core RGB-plus-geometry interface, we evaluate two modular extensions.

\paragraph{Calibrated two-view triangulation.}
The optional localization tool estimates a scene feature's 3D position from model-selected pixel correspondences in two synchronized views~\citep[Chapter~12]{hartley2004multiview}. Given back-projected camera centers $\mathbf c_i$ and unit ray directions $\mathbf r_i$, it computes the midpoint of the shortest connecting segment~\citep[Section~5.3]{hartley1997triangulation}:
\begin{equation}
\begin{aligned}
(\hat\alpha,\hat\beta)
 &=\underset{\alpha,\beta}{\operatorname{argmin}}\,
 \left\|\mathbf c_1+\alpha\mathbf r_1-\mathbf c_2-\beta\mathbf r_2\right\|_2^2,\\
\hat{\mathbf p}
 &=\tfrac12\left(\mathbf c_1+\hat\alpha\mathbf r_1+\mathbf c_2+\hat\beta\mathbf r_2\right),
\end{aligned}
\label{eq:triangulation_midpoint}
\end{equation}
keeping only positive-depth estimates that pass geometric screening on ray intersection angle, linear conditioning, ray separation, reprojection error, and single-pixel perturbation sensitivity (Appendix~\ref{app:geometry}). Rejected queries leave direct action control uninterrupted and consume zero simulation steps (example trace in Appendix~\ref{app:input_details}).

\paragraph{Route preview and execution.}
For long-range container transfers (evaluated on Pour Balls into Vase), an optional route interface pairs a pre-execution kinematic preview with shared transfer primitives. Adapting the planned-transfer interpolation and inverse-kinematics routines of HexaShell~\citep{hexashell2026}, the interface decouples Cartesian path validation from physical execution and returns phase-specific execution receipts upon interruption.

\section{Experimental Setup}\label{sec:protocol}
\subsection{Benchmark and evaluation metrics}
We evaluate on RoboDojo~\citep{chen2026robodojo}, which scores manipulation progress on a 0--100 scale. Following the primary four-category evaluation (excluding Open), we refer to the 34 tasks across Generalization (12 tasks, pooling standard and randomized layouts), Precision (eight tasks), Long-Horizon (eight tasks), and Memory (six tasks) as the core benchmark (Table~\ref{tab:all_tasks}). Each task score averages its $n_t$ scored layouts, $s_t=\frac{1}{n_t}\sum_{i=1}^{n_t}s_{t,i}$. Category means and the four-category overall score weight tasks equally within each category and categories equally overall:
\begin{equation}
S_c=\frac{1}{|\mathcal T_c|}\sum_{t\in\mathcal T_c}s_t,
\qquad S_{\mathrm{overall}}=\frac14\sum_{c=1}^{4} S_c.
\label{eq:benchmark_mean}
\end{equation}
Of 604 evaluations, 597 yielded a numerical score, with 8--20 scored layouts per task. Table~\ref{tab:task_profiles} lists the number of scored layouts for each task. The means exclude the seven evaluations without a score. Adding the eight Open tasks yields 42 tasks and $S_{\mathrm{all}}=(4S_{\mathrm{overall}}+S_{\mathrm{Open}})/5$; comparisons with the original RoboICL Report cover the 22 shared non-Open tasks under the same equal-category weighting.

For component and sensitivity studies, we evaluate matched scenes indexed by task, variant, layout, and seed, including all valid matched outcomes. Across $n_t$ matched scenes in task $t$, we report the mean paired score change
\begin{equation}
\overline\Delta_t=\frac1{n_t}\sum_{i=1}^{n_t}
\left(s^{\mathrm{test}}_{t,i}-s^{\mathrm{ref}}_{t,i}\right),
\label{eq:paired_score_change}
\end{equation}
together with per-scene outcomes. Each diagnostic scene is evaluated once per condition. Section~\ref{sec:findings} examines the corresponding trajectories and execution receipts.

\subsection{Implementation and system configuration}
For the 34 core tasks, we use a frozen GPT-6 Astra policy with one demonstration, 18 demonstration transitions, and up to six online interactions (J18/B6). The inputs include tool-call demonstration transitions, camera calibration, observation-bound wrist poses, and projected wrist grasp references. Inference uses extra-high reasoning effort and up to 50 images per request. Fifteen tasks include a short additional instruction. For the evaluated bimanual embodiment, the nominal grasp center lies at $\mathbf d^L=[0.150,0,0]$~m in link~6, and the low-level controller validates and executes admissible action-chunk prefixes at 25~Hz. Task-specific demonstration IDs, action horizons $H$, and optional task notes are summarized in Table~\ref{tab:task_profiles}, with full inference parameters in Appendix~\ref{app:task_profiles}.

In addition to the main benchmark, we run matched diagnostic comparisons covering context allocation, geometric references, and route assistance (Table~\ref{tab:cohorts}). The context-allocation study varies only $J/B$; the wrist-release comparison contrasts two system revisions that also updated prompts and demonstrations, and the head-projection and triangulation studies keep their respective prompt and tool setups. The Open protocol specifies zero-shot control with up to 25 online interactions (J0/B25). Published baselines are reported under their own released prompts, demonstrations, and tools.

\section{Evaluation and Analysis}\label{sec:experiments}
\subsection{Benchmark performance and specification compactness}\label{sec:overall_performance}
\begin{figure}[!htbp]
\centering\includegraphics[width=\linewidth]{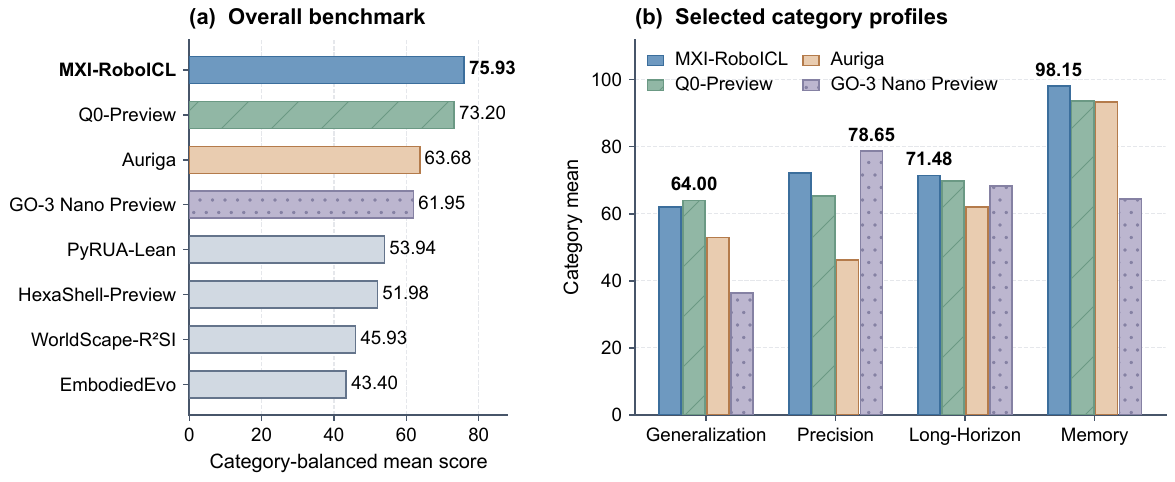}
\caption{\textbf{Overall and category-level benchmark performance.} (a)~Four-category equal-weight means for the eight selected systems on the 34 core RoboDojo tasks. (b)~Category means for the four highest-scoring systems in panel~(a), ranked by their four-category overall mean. Labels identify each category leader.}
\label{fig:performance_front}
\end{figure}

Across the 34 core RoboDojo tasks (597 scored layouts), MXI-RoboICL achieves a category-balanced mean of 75.93, the highest mean among the eight systems with four-category results in Table~\ref{tab:all_tasks} (Figure~\ref{fig:performance_front}a). Category rankings differ among the four systems with the highest overall scores (Figure~\ref{fig:performance_front}b): MXI-RoboICL leads in both Long-Horizon (71.48) and Memory (98.15, achieving 100.00 on five of six tasks), while Q0-Preview leads Generalization (64.00 vs.\ 61.95) and GO-3 Nano Preview leads Precision (78.65 vs.\ 72.13). MXI-RoboICL scores range from 11.67 on Store Laptop and Headphones and 20.00 on Sweep Blocks to 100.00 on seven tasks (Table~\ref{tab:all_tasks}).

\FloatBarrier
\begin{table}[p]
\centering\footnotesize
\caption{Selected published baselines on the 34 core benchmark tasks (excluding Open). Bold highlights MXI scores that match or exceed all listed baselines. Each category averages its constituent task means equally. MXI task means use 8--20 scored layouts each (597 in total). Table~\ref{tab:task_profiles} gives the count for each task.}\label{tab:all_tasks}
\setlength{\tabcolsep}{2.9pt}\renewcommand{\arraystretch}{1.01}
\begin{tabularx}{\linewidth}{@{}Y *{9}{c}@{}}
\toprule
& {\scriptsize PyRUA-} & {\scriptsize HexaShell-} & {\scriptsize WorldScape-} & \multirow{2}{*}{\scriptsize EmbodiedEvo} & {\scriptsize GO-3 Nano} & \multirow{2}{*}{\scriptsize Auriga} & \multirow{2}{*}{\scriptsize Q0-Preview} & \multirow{2}{*}{\scriptsize RoboICL} & {\scriptsize MXI-} \\
{\scriptsize Task} & {\scriptsize Lean} & {\scriptsize Preview} & {\scriptsize R\textsuperscript{2}SI} & & {\scriptsize Preview} & & & & {\scriptsize RoboICL} \\
\midrule
\multicolumn{10}{@{}l}{\textbf{Generalization}}\\
\addlinespace[2pt]
Stack bowls & 73.90 & 86.90 & 78.70 & 59.90 & 78.10 & 92.50 & 88.90 & -- & 90.75 \\
Push T & 86.00 & 96.00 & 82.00 & 86.00 & 68.00 & 86.00 & 100.0 & -- & \textbf{100.0} \\
Pack objects into box & 46.00 & 33.10 & 31.50 & 14.10 & 6.20 & 27.30 & 36.00 & -- & 44.75 \\
Fold clothes & 59.20 & 47.60 & 65.60 & 85.20 & 54.40 & 74.50 & 72.40 & -- & 72.00 \\
Hang mugs & 27.70 & 19.00 & 4.90 & 7.10 & 2.10 & 19.50 & 46.00 & -- & \textbf{48.33} \\
Sweep blocks & 6.00 & 8.00 & 0.00 & 2.00 & 0.00 & 40.70 & 24.00 & -- & 20.00 \\
Pour liquid into cup & 4.00 & 2.00 & 4.00 & 26.00 & 20.00 & 7.30 & 74.00 & -- & 45.00 \\
Make toast & 21.50 & 1.50 & 37.50 & 5.00 & 3.00 & 28.70 & 40.50 & -- & 27.94 \\
Arrange largest number & 80.10 & 30.20 & 71.00 & 48.30 & 67.80 & 90.90 & 91.40 & -- & \textbf{92.25} \\
Sort nesting dolls by size & 70.00 & 52.00 & 8.00 & 14.00 & 44.00 & 61.30 & 84.00 & -- & \textbf{95.00} \\
Store laptop and headphones & 4.80 & 4.80 & 53.20 & 2.80 & 4.00 & 7.10 & 10.80 & -- & 11.67 \\
Stack blocks & 100.0 & 89.50 & 79.00 & 72.20 & 89.80 & 98.30 & 100.0 & -- & 95.75 \\
\rowcolor{resultneutral}\textbf{Category mean} & 48.27 & 39.22 & 42.95 & 35.22 & 36.45 & 52.90 & 64.00 & -- & 61.95 \\
\addlinespace[5pt]
\multicolumn{10}{@{}l}{\textbf{Precision}}\\
\addlinespace[2pt]
Fasten screws & 80.60 & 29.80 & 35.40 & 55.60 & 96.40 & 80.70 & 86.80 & 49.80 & 77.50 \\
Insert tubes & 66.40 & 40.80 & 11.60 & 46.00 & 95.20 & 61.30 & 64.40 & 40.80 & 70.00 \\
Plug in charger & 16.00 & 32.00 & 20.00 & 6.00 & 70.00 & 20.70 & 44.00 & 0.00 & \textbf{75.00} \\
Pour balls into vase & 66.00 & 80.00 & 42.00 & 22.00 & 72.00 & 38.00 & 80.00 & 0.00 & \textbf{80.00} \\
Play Xylophone & 62.00 & 58.00 & 10.00 & 10.00 & 100.0 & 77.30 & 100.0 & 44.00 & 65.00 \\
Deposit coin & 44.00 & 26.40 & 7.60 & 37.60 & 54.00 & 42.50 & 50.40 & 78.00 & \textbf{83.00} \\
Insert key & 0.00 & 15.00 & 9.90 & 15.00 & 41.60 & 14.80 & 19.80 & 15.00 & 40.50 \\
Build tower & 23.20 & 48.00 & 51.60 & 9.00 & 100.0 & 35.20 & 77.00 & 80.60 & 86.00 \\
\rowcolor{resultneutral}\textbf{Category mean} & 44.77 & 41.25 & 23.51 & 25.15 & 78.65 & 46.30 & 65.30 & 38.53 & 72.13 \\
\addlinespace[5pt]
\multicolumn{10}{@{}l}{\textbf{Long-Horizon}}\\
\addlinespace[2pt]
Put bottles into dustbin & 92.20 & 70.50 & 98.80 & 71.20 & 90.40 & 89.30 & 90.50 & 62.50 & 91.00 \\
Play tic tac toe & 97.20 & 99.00 & 72.90 & 100.0 & 100.0 & 95.00 & 94.10 & 98.75 & 98.75 \\
Classify objects & 97.10 & 85.30 & 91.90 & 35.50 & 79.70 & 97.70 & 96.40 & 85.50 & \textbf{100.0} \\
Fill pen holder & 23.50 & 6.10 & 32.30 & 0.90 & 17.80 & 43.00 & 67.80 & 29.80 & 46.25 \\
Fill egg holder & 21.20 & 8.80 & 17.20 & 15.80 & 5.40 & 11.10 & 8.20 & 21.30 & \textbf{39.50} \\
Organize table & 25.00 & 14.00 & 61.50 & 35.00 & 74.00 & 69.00 & 79.00 & 55.00 & \textbf{83.33} \\
Play stacking toy & 78.20 & 57.60 & 13.20 & 12.20 & 78.40 & 64.70 & 80.40 & 0.00 & 53.00 \\
Make kong & 0.00 & 2.00 & 24.00 & 0.00 & 100.0 & 27.30 & 42.00 & 0.00 & 60.00 \\
\rowcolor{resultneutral}\textbf{Category mean} & 54.30 & 42.91 & 51.48 & 33.83 & 68.21 & 62.10 & 69.80 & 44.11 & \textbf{71.48} \\
\addlinespace[5pt]
\multicolumn{10}{@{}l}{\textbf{Memory}}\\
\addlinespace[2pt]
Cover blocks & 100.0 & 100.0 & 98.60 & 84.60 & 100.0 & 84.60 & 100.0 & 100.0 & \textbf{100.0} \\
Match and pick from conveyor & 86.00 & 74.00 & 78.00 & 60.00 & 28.00 & 96.70 & 84.00 & 65.00 & \textbf{100.0} \\
Swap T & 92.00 & 96.00 & 20.00 & 88.00 & 96.00 & 91.30 & 100.0 & 80.00 & 88.89 \\
Press by number & 0.00 & 96.00 & 80.00 & 88.00 & 100.0 & 96.00 & 92.00 & 100.0 & \textbf{100.0} \\
Imitate sorting sequence & 92.40 & 63.20 & 44.10 & 75.80 & 27.00 & 95.30 & 96.10 & 75.00 & \textbf{100.0} \\
Swap blocks & 40.00 & 78.00 & 74.00 & 80.00 & 36.00 & 96.70 & 90.00 & 0.00 & \textbf{100.0} \\
\rowcolor{resultneutral}\textbf{Category mean} & 68.40 & 84.53 & 65.78 & 79.40 & 64.50 & 93.40 & 93.68 & 70.00 & \textbf{98.15} \\
\addlinespace[5pt]
\midrule \textbf{Overall, four categories} & 53.94 & 51.98 & 45.93 & 43.40 & 61.95 & 63.68 & 73.20 & -- & \textbf{75.93} \\
\bottomrule
\end{tabularx}
\par\smallskip\raggedright\footnotesize
Leaderboard contributors are PKU DAGroup (PyRUA-Lean), HexaFuture (HexaShell-Preview), Manifold AI (WorldScape-R\textsuperscript{2}SI), Einsia.AI (EmbodiedEvo), AGIBOT (GO-3 Nano Preview), and Qoo Tech (Q0-Preview). Auriga scores come from StellarEdge AI. RoboICL scores follow Table~2 of \citet{liu2026roboiclreportbase}, who assigned zero to five unevaluated core tasks. Dashes denote unavailable scores. Published baseline aggregates follow their sources (Appendix~\ref{app:tasks}). Seven runs without numerical scores (three Make Toast, two Cover Blocks, and two Swap T) are excluded from the means.
\end{table}

\FloatBarrier

\paragraph{Extension to Open tasks.}
The recorded Open protocol is zero-shot (J0/B25). MXI-RoboICL scores 73.13 on Open, giving a five-category mean of 75.37 across all 42 tasks (Table~\ref{tab:open_tasks}). It reaches 100.00 on Solve Equation and Stack Blocks by Language, while Store Tools in Toolbox remains at 10.00.

\begingroup
\footnotesize\setlength{\tabcolsep}{2.9pt}\renewcommand{\arraystretch}{1.04}
\begin{table}[!htbp]
\centering\footnotesize
\caption{Open task scores and the five-category mean for the same selected baselines as Table~\ref{tab:all_tasks}. Bold highlights MXI scores that match or exceed all listed baselines.}\label{tab:open_tasks}
\begin{tabularx}{\linewidth}{@{}Y *{9}{c}@{}}
\toprule
& {\scriptsize PyRUA-} & {\scriptsize HexaShell-} & {\scriptsize WorldScape-} & \multirow{2}{*}{\scriptsize EmbodiedEvo} & {\scriptsize GO-3 Nano} & \multirow{2}{*}{\scriptsize Auriga} & \multirow{2}{*}{\scriptsize Q0-Preview} & \multirow{2}{*}{\scriptsize RoboICL} & {\scriptsize MXI-} \\
{\scriptsize Task} & {\scriptsize Lean} & {\scriptsize Preview} & {\scriptsize R\textsuperscript{2}SI} & & {\scriptsize Preview} & & & & {\scriptsize RoboICL} \\
\midrule
\multicolumn{10}{@{}l}{\textbf{Open}}\\*
\addlinespace[3pt]
Align blocks & 76.00 & 78.00 & 96.00 & 98.00 & 88.00 & 90.70 & 92.00 & 90.00 & 95.00 \\
Solve equation & 72.00 & 86.00 & 66.00 & 70.00 & 82.00 & 87.30 & 100.0 & 86.00 & \textbf{100.0} \\
Stack blocks by language & 100.0 & 96.40 & 78.00 & 51.60 & 81.60 & 96.80 & 95.20 & 79.20 & \textbf{100.0} \\
General pickup & 86.00 & 82.00 & 86.00 & 84.00 & 16.00 & 93.30 & 92.00 & 90.00 & \textbf{95.00} \\
Classify objects by language & 94.60 & 79.40 & 66.80 & 58.00 & 74.60 & 92.10 & 88.80 & 70.80 & 85.00 \\
Pick from conveyor by image & 22.00 & 28.00 & 0.00 & 52.00 & 0.00 & 44.70 & 70.00 & 22.00 & 40.00 \\
Store tools in toolbox & 15.50 & 14.00 & 0.50 & 0.50 & 51.50 & 13.30 & 17.00 & 0.00 & 10.00 \\
Pour by language & 18.40 & 0.00 & 0.00 & 0.40 & 100.0 & 4.90 & 70.60 & 0.00 & 60.00 \\
\rowcolor{resultneutral}\textbf{Category mean} & 60.56 & 57.97 & 49.16 & 51.81 & 61.71 & 65.40 & 78.20 & 54.75 & 73.13 \\
\addlinespace[7pt]
\midrule\textbf{Overall, five categories} & 55.26 & 53.18 & 46.58 & 45.08 & 61.90 & 64.00 & 74.20 & -- & \textbf{75.37} \\
\bottomrule
\end{tabularx}
\end{table}
\endgroup

\paragraph{Gain over the original RoboICL policy.}
On the 22 non-Open tasks reported in RoboICL, MXI-RoboICL raises the three-category mean from 50.88 to 80.58, a gain of 29.71 points (Table~\ref{tab:roboicl_shared}). Scores increase on 19 tasks and tie on three. On the 17 tasks evaluated by both methods, excluding the five tasks scored zero without evaluation in the original report, the category-balanced mean rises from 64.73 to 81.53 (+16.80). Sections~\ref{sec:core_designs} and~\ref{sec:optional_tools} examine the input designs and optional tools.

\begin{table}[!htbp]
\centering\small
\caption{Comparison on the 22 non-Open tasks shared with the original RoboICL Report (Table~2~\citep{liu2026roboiclreportbase}, including five tasks assigned zero without evaluation). Shared Mean weights the three categories equally; differences are computed prior to rounding.}
\label{tab:roboicl_shared}
\begin{tabularx}{\linewidth}{@{}Y r r r r@{}}
\toprule
System & Precision & Long-Horizon & Memory & Shared Mean\\\midrule
RoboICL Report & 38.53 & 44.11 & 70.00 & 50.88\\
MXI-RoboICL & \textbf{72.13} & \textbf{71.48} & \textbf{98.15} & \textbf{80.58}\\
Difference & $+33.60$ & $+27.37$ & $+28.15$ & $+29.71$\\\bottomrule
\end{tabularx}
\end{table}

\begin{figure}[!htbp]
\centering\includegraphics[width=\linewidth]{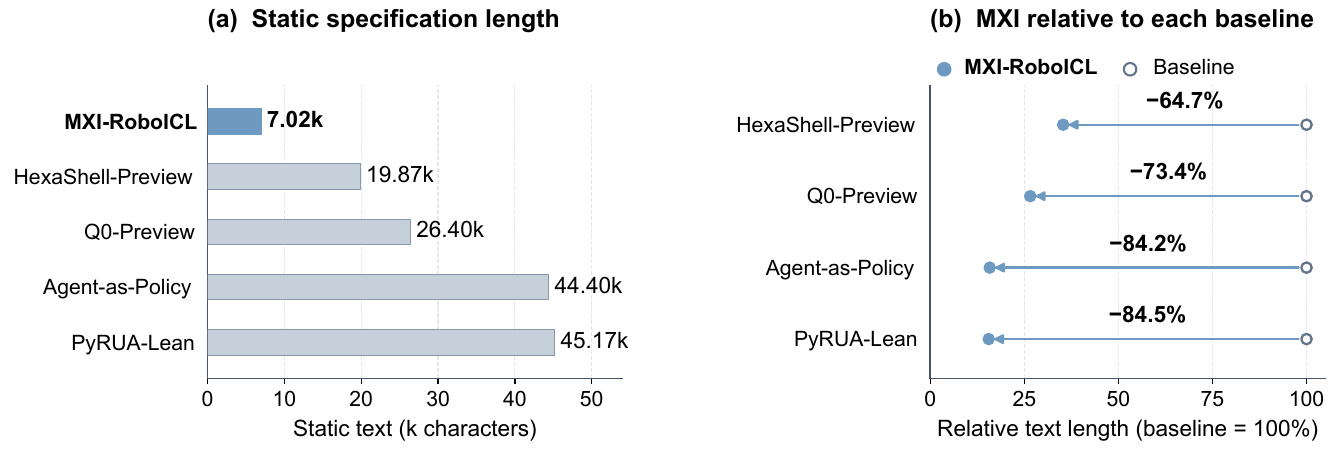}
\caption{\textbf{Compact static specifications.} (a)~Median static-text length for five systems across 34 tasks, ordered from shortest to longest; MXI is highlighted in blue. Counts include instructions, tool definitions or manuals, and static task notes and references; MXI uses the core specification defined in the text. (b)~Each comparator is normalized to 100\% (open circle); the arrow points to MXI's relative length (blue circle). Negative labels give the percentage reduction from the comparator to MXI, $100(L_{\mathrm{MXI}}/L_{\mathrm{baseline}}-1)$. Appendix~\ref{app:request_text} describes the counting protocol.}
\label{fig:text_footprint}
\end{figure}

\paragraph{Static specification length.}
We compare five released agent specifications across the same 34 tasks (Figure~\ref{fig:text_footprint}). For each release, we count its instructions, tool definitions or manuals, and any static task notes and reference documents it supplies. For MXI-RoboICL, we count the core specification with the \act{} schema and task instructions, excluding optional localization and route-tool definitions. Its median length is 7,018 characters, 64.7--84.5\% shorter than the four baselines. At runtime, context also includes demonstrations, interaction history, robot state, and per-frame geometry. Appendix~\ref{app:request_text} describes the counting protocol and full-request measurements. The supplementary data identify the releases.

\FloatBarrier
\subsection{Evaluation of the core input designs}\label{sec:core_designs}\label{sec:geometry_tool_ablations}
\paragraph{Demonstration-focused context allocation.}
Across five matched Make Kong layouts, the mean score rises from 20 with J12/B12 to 40 with J18/B6. Only layout~7 improves, from 0 to 100, while the other four scores are unchanged (Appendix Table~\ref{tab:server_allocation}).

\paragraph{Wrist-camera pose consistency.}
At five states per arm, the wrist-camera poses calculated from hand poses and camera mounts agree with direct simulator queries to numerical precision (Appendix~\ref{app:wrist_validation}).

\begin{figure}[!htbp]
\centering\includegraphics[width=\linewidth]{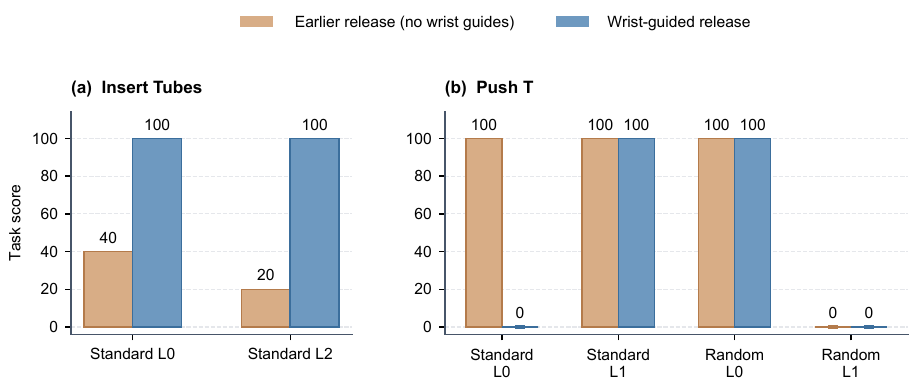}
\caption{\textbf{Comparison of earlier and wrist-guided releases across six shared scenes.} Orange bars denote the earlier release without wrist guides and blue bars denote the wrist-guided release. Panels separate Insert Tubes from Push T and show every paired scene.}
\label{fig:wrist_versions_plot}
\end{figure}

\paragraph{Wrist-guided system comparison.}
We compare two releases on six shared scenes (Figure~\ref{fig:wrist_versions_plot}). Along with wrist guides, the later release updates context allocation, task notes, demonstrations, and routing. Insert Tubes improves on both tested layouts ($40\rightarrow100$ and $20\rightarrow100$), while Push T shows one regression ($100\rightarrow0$) and three ties.

The contact geometry offers a possible explanation for this difference. Tube insertion requires aligning a grasped tube with a narrow slot, whereas Push T relies on lateral pushing contact. A grasp-center reference may therefore help more during insertion than when choosing a pushing contact.

\subsection{Optional geometric and execution extensions}\label{sec:optional_tools}
\begin{figure}[!htbp]
\centering\includegraphics[width=\linewidth]{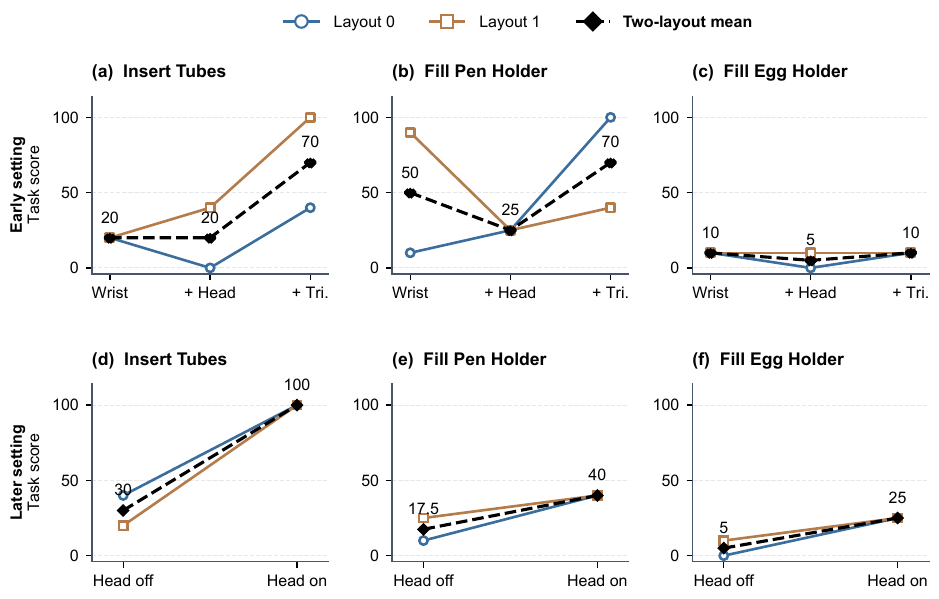}
\caption{\textbf{Head-view projections and triangulation across two geometry evaluation settings.} Each column shows one task; colored lines identify layouts and dashed black lines show their mean. (a--c)~Early setting (top row): wrist guides, added head guides, and then the triangulation interface (18 episodes). (d--f)~Later setting (bottom row): head guides off and on, with triangulation and revised grasp--release guidance shared by both conditions (12 episodes). Per-scene results are listed in Appendix~\ref{app:geometry_extended}.}
\label{fig:section5_head_projection}
\end{figure}

\paragraph{Head-view grasp projections.}
Adding head-view grasp projections produces different outcomes in the two evaluation settings (Figure~\ref{fig:section5_head_projection}). In the later setting---where both conditions include triangulation and revised grasp--release guidance---adding head projections improves all six matched scenes, raising two-layout means from 30 to 100 on Insert Tubes, 17.5 to 40 on Fill Pen Holder, and 5 to 25 on Fill Egg Holder. In the earlier setting without triangulation, however, head markers reduce performance on Fill Pen Holder ($50\rightarrow25$, driven by L1 dropping $90\rightarrow25$) and Fill Egg Holder ($10\rightarrow5$). Section~\ref{sec:findings} examines the corresponding failure trajectories.

\begin{figure}[!htbp]
\centering\includegraphics[width=\linewidth]{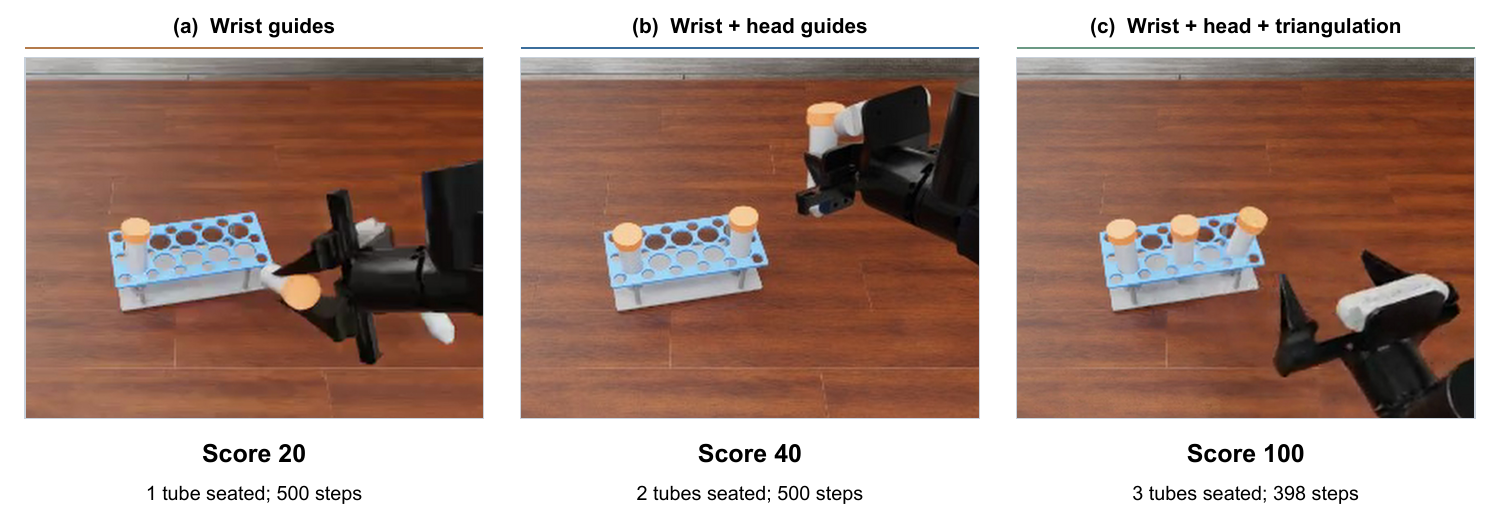}
\caption{\textbf{Terminal states for Insert Tubes L1 (early geometry study).} Identically cropped head-camera frames at episode termination show one, two, and three seated tubes corresponding to scores of 20 (500 steps), 40 (500 steps), and 100 (398 steps).}
\label{fig:tube_terminal}
\end{figure}

\paragraph{Two-view triangulation.}
In the early geometry setting, adding calibrated two-view triangulation to the wrist-and-head configuration (WH to WHT, including localization instructions and a response-selection setting) improves five of six scenes and ties one, raising task means from 20 to 70 on Insert Tubes, 25 to 70 on Fill Pen Holder, and 5 to 10 on Fill Egg Holder. On Insert Tubes L1, the WHT configuration seats all three tubes in 398 simulation steps, while wrist-only and wrist-plus-head policies exhaust the 500-step budget with only one and two tubes seated (Figure~\ref{fig:tube_terminal}). On Fill Pen Holder L1, this configuration recovers part of the head-guide drop ($25\rightarrow40$) without matching the wrist-only trajectory (90).

\begin{figure}[!htbp]
\centering
\includegraphics[width=\linewidth]{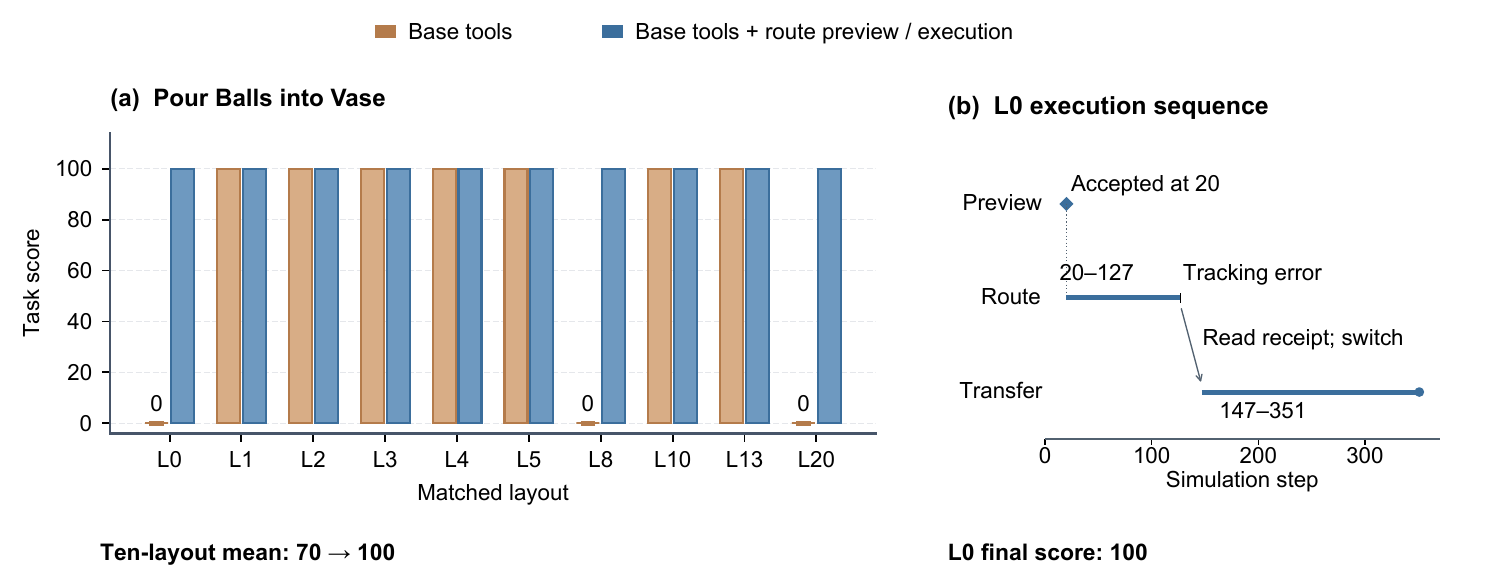}
\caption{\textbf{Route assistance on Pour Balls into Vase.} (a)~Scores on ten matched layouts, with the mean increasing from 70 to 100. Layouts L0, L8, and L20 rise from 0 to 100; seven stay at 100. Both conditions share the demonstration, prompt, and 600-step budget. (b)~The L0 route passes preview at step 20 but stops on a tracking error at step 127. After reading the receipt, the policy switches to a shared transfer primitive and completes pouring during steps 147--351.}
\label{fig:section5_route_planning}
\end{figure}

\paragraph{Route preview and execution.}
On ten matched Pour Balls into Vase layouts under a fixed demonstration, prompt, and 600-step budget, adding route preview and execution on top of shared transfer primitives raises the mean score from 70 to 100---resolving all three previously failed layouts (L0, L8, L20: $0\rightarrow100$) while maintaining 100 on the remaining seven (Figure~\ref{fig:section5_route_planning}). Section~\ref{sec:findings} follows one rollout in which a tracking error is followed by a receipt-guided switch to a transfer primitive.

\FloatBarrier
\subsection{Sensitivity to demonstration selection}\label{sec:demo_choice}
\paragraph{Targeted demonstration replacement.}
Replacing Demonstration 0 with a task-specific alternative while holding policy and prompts fixed (12 matched pairs across three tasks; Appendix~\ref{app:demo_extended}) raises Pack Objects into Box from 18.3 to 54.2 (+71.7 across three randomized layouts, with standard layouts unchanged overall). Conversely, Hang Mugs dips slightly from 21.3 to 20.0 and Sweep Blocks drops from 50 to 0 across two scenes, showing that a static demonstration swap does not transfer uniformly across tasks.

\begin{figure}[H]
\centering\includegraphics[width=0.86\linewidth]{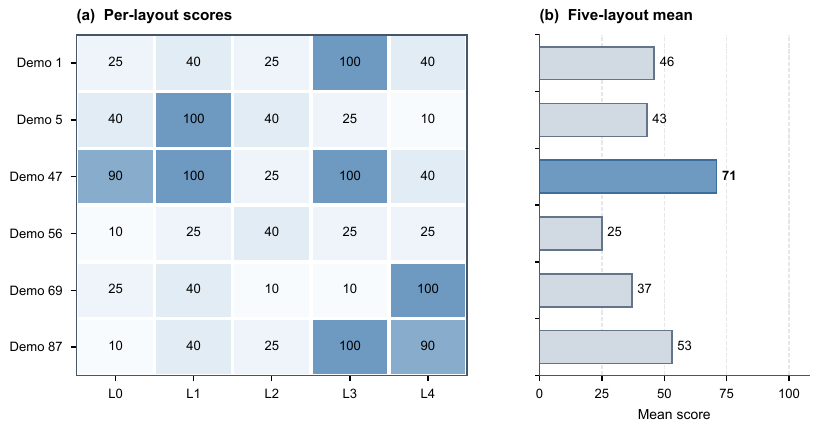}
\caption{\textbf{Demonstration sensitivity across five Fill Pen Holder layouts.} Rows identify demonstration episode IDs and columns identify layouts; each cell reports one rollout score, with five-layout means on the right.}
\label{fig:server_demo}
\end{figure}

\paragraph{Scene-dependent demonstration rankings.}
Evaluating six distinct demonstrations across Fill Pen Holder layouts L0--L4 (J18/B6, $H=15$) produces five-layout means ranging from 25 to 71 (Figure~\ref{fig:server_demo}). No single demonstration dominates every scene: Demo 47 achieves the highest overall mean (71), yet scores 40 on L4 where Demo 69 reaches 100. Plug in Charger exhibits the same layout-dependent ranking across demonstrations (Appendix~\ref{app:demo_grids}). Appendix~\ref{app:information_extended} examines sensitivity to task information.

\FloatBarrier

\section{Discussion and Failure Analysis}\label{sec:findings}
We examine execution traces to analyze contact stability, geometric localization, and recovery after interrupted motion.

\begin{figure}[!htbp]
\centering\includegraphics[width=\linewidth]{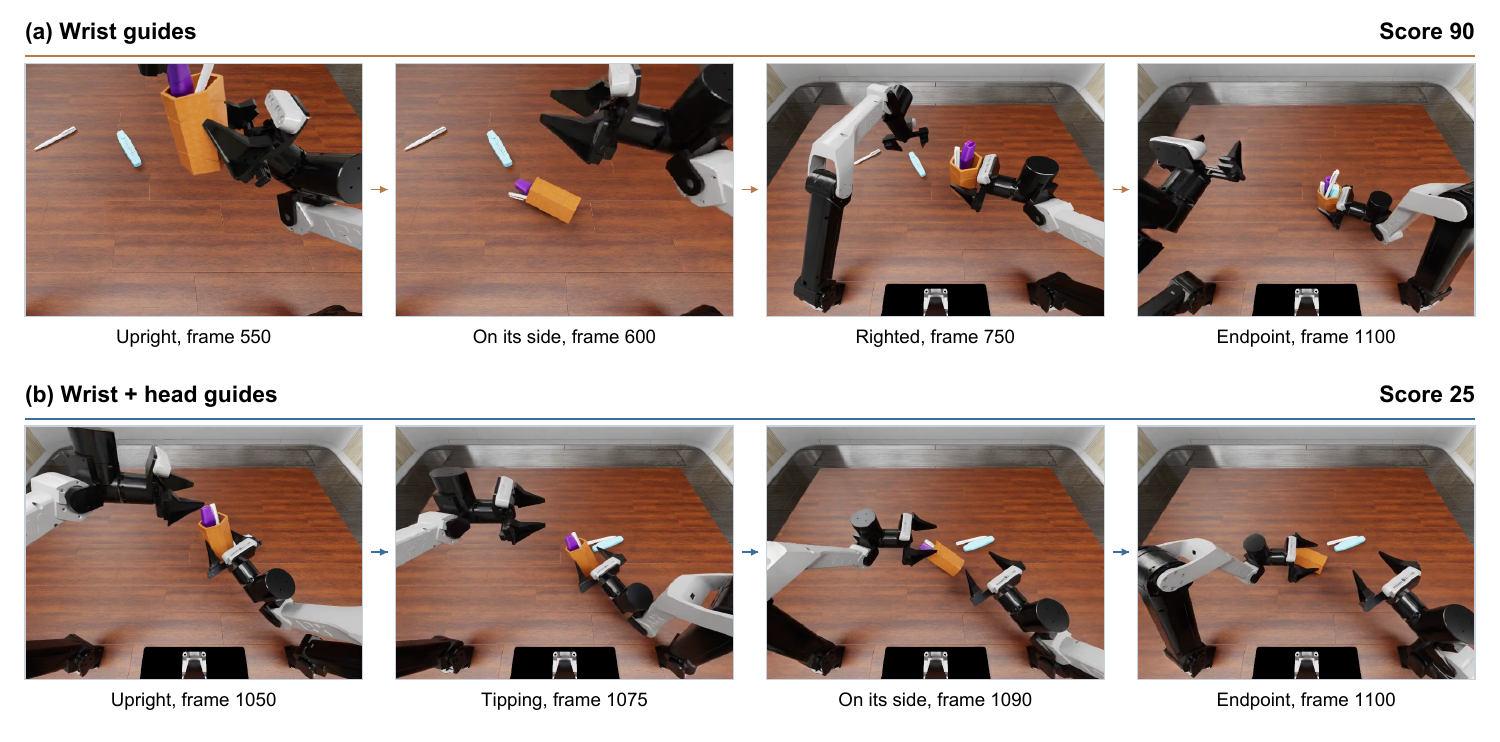}
\caption{\textbf{Recovery trajectories after container instability in Fill Pen Holder L1 (early geometry study).} Each row follows its own event sequence in native head-camera video frames. The wrist-only rollout tips the holder by frame 600, rights it by frame 750, and ends upright (score 90). The head-augmented run tips the holder near termination and ends with it on its side (score 25). Wrist-only frames 550 and 600 are local crops; the remaining panels show full camera views.}
\label{fig:pen_failure}
\end{figure}

\paragraph{Contact stability and recovery timing.}
In Fill Pen Holder L1 (early geometry study), the wrist-only policy scores 90 while the head-augmented policy scores 25. Native head-camera frames show that both rollouts tip the holder onto its side, at different times and with different recovery outcomes (Figure~\ref{fig:pen_failure}). In the wrist-only trajectory, the container tips between frames 550 and 600, and the robot rights it by frame 750. The holder stays upright through termination (frame 1100). In the head-augmented trajectory, the disturbance occurs much later (frames 1050--1090), leaving the holder overturned and one pen outside at episode end. On L0 with Demo 47, the robot inserts four pens and then tips the holder. This rollout scores 90 despite the loss of stability.

\paragraph{Localization checks and task completion.}
Fifteen of 53 triangulation queries satisfy the geometric screening thresholds. Fill Pen Holder L0 scores 100 despite a rejected query, while Fill Egg Holder L1 scores 10 after seven accepted queries (Table~\ref{tab:early_geometry}).

\paragraph{Closed-loop fallback via execution receipts.}
In Pour Balls into Vase L0, a route passes kinematic preview at step~20, yet execution halts on a tracking error at step~127. Reading the interruption receipt, the policy switches to a shared transfer primitive and completes pouring across steps~147--351 (score 100).

\Needspace{5\baselineskip}
\paragraph{Scope and limitations.}
MXI-RoboICL relies on accurate calibration and synchronized camera poses. Calibration drift or finger deformation can displace the projected references. These markers reflect idealized robot geometry, so contact, support, and slip must still be judged from visual observations and execution feedback.

\section{Conclusion}\label{sec:conclusion}
We presented MXI-RoboICL, combining demonstration-focused context allocation, observation-bound camera geometry, and visual--numerical grasp references for frozen-VLM bimanual control. It achieves a category-balanced score of 75.93 on 34 core RoboDojo tasks (597 scored layouts) and improves the three-category mean over the original RoboICL Report by 29.71 points on 22 shared non-Open tasks. Its core static specification is the shortest in the five-system text comparison. Compared with the earlier configuration, the wrist-guided configuration scores higher on both Insert Tubes layouts and shows no improvement on the four Push T layouts. On Fill Pen Holder and Plug in Charger, the highest-scoring demonstration varies across layouts, suggesting that the initial scene could guide demonstration selection.

\FloatBarrier
\label{main-text-end}
\clearpage

\begingroup
\raggedright
\interlinepenalty=10000
\urlstyle{same}
\bibliography{references,report_references}
\endgroup

\clearpage
\appendix
\section{Implementation and Geometric Validation}\label{app:geometry}
For our robot embodiment, the grasp center is located at $[0.150,0,0]$~m in link~6. For both demonstrations and live rollouts, we map the previous normalized gripper command $g\in[0,1]$ to a symmetric URDF-clipped finger position,
\begin{equation}
\hat q(g)=\operatorname{clip}(-0.010+0.054g,\,0,\,0.044),
\end{equation}
yielding a command-derived inner pad separation of $\hat w(g)=0.000808+2\hat q(g)$~m rather than a directly measured opening.

Appendix~\ref{app:wrist_validation} evaluates wrist-camera transform composition against direct simulator camera queries.

\paragraph{Two-view localization checks.}
The optional localization tool solves Eq.~\eqref{eq:triangulation_midpoint} via linear least squares and filters estimates using five geometric thresholds: ray intersection angle $\ge 1^\circ$, linear-system condition number $\le 10^6$, positive depths $>10^{-8}$~m, in-bounds reprojection error $\le 2$~pixels in both views, and minimum ray separation $\le 0.02$~m. It additionally perturbs each of the four input pixel coordinates by $\pm 1$~pixel and rejects estimates whose 3D midpoint shifts by more than $0.02$~m.

\paragraph{Triptych projection conventions.}
Each image is paired with its capture-time robot state, camera pose, intrinsics, and dimensions. Under an image resize by factors $(s_x,s_y)$, intrinsics scale as $\mathbf K'=\operatorname{diag}(s_x,s_y,1)\mathbf K$. Points are projected and bounds-checked in each camera tile (left wrist, head, right wrist) before applying horizontal triptych offsets.

\subsection{Simulator wrist-pose consistency}\label{app:wrist_validation}
\begin{figure}[!htbp]
\centering\includegraphics[width=\linewidth]{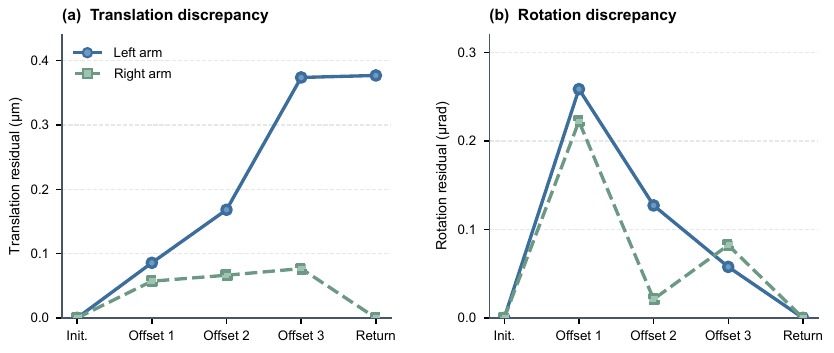}
\caption{\textbf{Wrist-camera pose consistency across sampled simulator states.} Translation (a) and rotation (b) discrepancies between composed hand-to-camera transforms and direct simulator pose queries across initial pose, three offsets, and return.}
\label{fig:server_wrist}
\end{figure}

To verify hand-to-camera transform composition in simulation, we extract the fixed link-to-camera mount from a direct simulator camera query at the initial pose, then compare recomposed wrist-camera poses against direct simulator queries across three joint-offset motions and return to origin (five states per arm; ten comparisons total). Hand displacements reach 26.25~mm / 0.16056~rad on the left arm and 23.10~mm / 0.13488~rad on the right arm. Maximum composition residuals are $3.77\times10^{-7}$~m in translation and $2.59\times10^{-7}$~rad in rotation (Figure~\ref{fig:server_wrist}), while the standard extrinsics interface matches simulator queries within $0$~m and $6.20\times10^{-8}$~rad.

\subsection{Geometry beyond robot calibration}
Robot calibration supplies camera rays and gripper poses, while 3D object coordinates require additional scene information. Intersecting a camera ray $(\mathbf c, \mathbf r)$ with a known horizontal support plane $z=h$ yields
\begin{equation}
\mathbf p=\mathbf c+\frac{h-c_z}{r_z}\,\mathbf r,\qquad r_z\ne0,
\end{equation}
when the target rests on that plane. Two-view triangulation avoids assuming a known table height, instead requiring accurate cross-view pixel correspondence and sufficient view parallax; grasped tools further introduce an object-dependent grasp-to-tip offset.

\subsection{Static specifications and runtime context}\label{app:request_text}
Figure~\ref{fig:text_footprint} compares five systems over the same 34 tasks. We count the instructions, tool schemas or manuals, and static task references supplied by each release, including official task documentation where present. Each component is counted once in Unicode characters, with compact JSON serialization for tool schemas. We report the median task-level count. Episode-specific instructions, images, demonstrations, robot state, interaction history, on-demand file reads, and provider-supplied system text are excluded.

For MXI-RoboICL, the core specification contains policy instructions, the \act{} schema, task notes, and official task documentation, excluding optional localization and route-tool definitions. All counts are computed from the release files provided in the supplementary data alongside the publicly released specifications for HexaShell-Preview, Q0-Preview, Agent-as-Policy, and PyRUA-Lean.

Runtime context is measured separately. Three requests from the earlier J12/B12 configuration contain 161,162--205,786 text characters, excluding images and transport framing: observation geometry accounts for 87.4k--111.0k characters, actions and receipts for 41.7k--49.4k, and robot state for 19.5k--24.8k.

\FloatBarrier
\section{Benchmark Sources and Task Configurations}\label{app:benchmark}\label{app:traces}\label{app:archive}
The supplementary data summarize all 597 core-task scores and include task configurations, paired diagnostic results (Table~\ref{tab:cohorts}), and source versions and component counts for the static-text comparison.

\subsection{Benchmark sources}\label{app:tasks}\label{app:open_scores}
For PyRUA-Lean (PyRUA), HexaShell-Preview (Hexa), WorldScape-R\textsuperscript{2}SI (World), EmbodiedEvo (Evo), GO-3 Nano Preview (GO3), and Q0-Preview (Q0), Tables~\ref{tab:all_tasks} and~\ref{tab:open_tasks} report progress scores from the \href{https://robodojo-benchmark.com/leaderboard?bench=sim}{RoboDojo simulation leaderboard} (5 December 2026). For Auriga we use task scores from Table~18 and category and five-category scores from Table~4 of its \href{https://auriga.stelledge.com/assets/docs/Auriga-Technical-Report.pdf}{technical report}. The four-category mean for Auriga averages the four published category scores. RoboICL scores follow Table~2 of the original report~\citep{liu2026roboiclreportbase}.

\Needspace{3\baselineskip}
The initial evaluation yielded 591 scores. Six additional evaluations of Organize Table brought the total to 597, with the task mean unchanged at 83.33 across nine scored layouts. For Generalization, we average MXI's scored layouts within each task. Giving the standard and randomized variants equal weight, as on the leaderboard, yields 61.91 for Generalization and 75.92 across the four categories.

A five-category mean is shown only for systems with scores in all five categories; the original RoboICL Report covers four. The Open mean is computed from the eight tasks in Table~\ref{tab:open_tasks}.

The Open protocol specifies zero-shot control with up to 25 online interactions (J0/B25), \texttt{xhigh} reasoning, and a 50-image context limit. The available Open results are task means.

\subsection{Task-to-configuration mapping}\label{app:task_profiles}
All 34 core tasks use one demonstration with 18 sampled action windows and up to six online interactions. The common inputs (C) include tool-call demonstration transitions, camera calibration, observation-bound wrist poses, and wrist grasp references. Fifteen tasks additionally receive a short task-specific instruction (C+N). Head-camera calibration is included; head-view grasp markers are an optional extension evaluated separately.

\paragraph{Demonstrations and route-tool protocol.}
For each demonstration in Table~\ref{tab:task_profiles}, we sample 18 non-overlapping action windows uniformly across the episode, from the first window through the last that satisfies the action limits. The route-tool study compares shared transfer primitives with and without route preview and execution on ten matched layouts (Section~\ref{sec:optional_tools}).

\begin{table}[H]
\centering\small
\caption{Context allocation on five matched Make Kong layouts (seed 0, $H=10$). Both allocations use the same code, demonstration, model, and instructions, with a limit of 48 triptychs.}
\label{tab:server_allocation}
\begin{tabular*}{0.74\linewidth}{@{\extracolsep{\fill}}l c c c c c c@{}}
\toprule
& \multicolumn{5}{c}{Layout} & \\
\cmidrule(lr){2-6}
Demo / Online & L5 & L6 & L7 & L8 & L9 & Mean \\\midrule
12 / 12 & 0 & 0 & 0 & 0 & 100 & 20 \\
18 / 6 & 0 & 0 & \textbf{100} & 0 & 100 & \textbf{40} \\
\bottomrule
\end{tabular*}
\end{table}

\paragraph{Inference and execution.}
For the core tasks, the reasoning-effort setting is \texttt{xhigh}. Each action-chunk prediction contains $H$ action rows, with task-specific horizons listed in Table~\ref{tab:task_profiles}; no action-correction retries are used. Episodes follow the simulation-step limit supplied by each task environment, with no additional cap on dialogue turns, total tokens, or elapsed time.

\clearpage
\begin{table}[H]
\centering\footnotesize
\caption{Input settings and scored layouts for the 34 core tasks. Demo ID identifies the demonstration episode and $H$ is the action-chunk horizon. Bold counts give category totals. C denotes the common demonstration and wrist-geometry inputs; C+N adds a task-specific instruction.}\label{tab:task_profiles}
\setlength{\tabcolsep}{4pt}\renewcommand{\arraystretch}{1.0}
\begin{tabular*}{0.91\linewidth}{@{\extracolsep{\fill}}l c c c c@{}}
\toprule
Task & Input setting & Demo ID & $H$ & Scored layouts \\\midrule
\multicolumn{4}{@{}l}{\textbf{Generalization}} & \textbf{224}\\
Stack bowls & C & 1 & 15 & 20 \\
Push T & C+N & 0 & 10 & 20 \\
Pack objects into box & C+N & 37 & 20 & 20 \\
Fold clothes & C & 0 & 10 & 20 \\
Hang mugs & C+N & 0 & 15 & 15 \\
Sweep blocks & C+N & 0 & 15 & 20 \\
Pour liquid into cup & C+N & 0 & 5 & 20 \\
Make toast & C+N & 6 & 20 & 17 \\
Arrange largest number & C & 0 & 15 & 20 \\
Sort nesting dolls by size & C & 0 & 15 & 20 \\
Store laptop and headphones & C+N & 0 & 15 & 12 \\
Stack blocks & C & 0 & 10 & 20 \\
\addlinespace[3pt]
\multicolumn{4}{@{}l}{\textbf{Precision}} & \textbf{150}\\
Fasten screws & C+N & 0 & 25 & 20 \\
Insert tubes & C & 0 & 10 & 20 \\
Plug in charger & C & 0 & 5 & 20 \\
Pour balls into vase & C+N & 0 & 10 & 10 \\
Play Xylophone & C & 0 & 10 & 20 \\
Deposit coin & C & 0 & 5 & 20 \\
Insert key & C+N & 0 & 5 & 20 \\
Build tower & C & 0 & 15 & 20 \\
\addlinespace[3pt]
\multicolumn{4}{@{}l}{\textbf{Long-Horizon}} & \textbf{129}\\
Put bottles into dustbin & C & 10 & 10 & 20 \\
Play tic tac toe & C & 0 & 15 & 20 \\
Classify objects & C+N & 0 & 15 & 20 \\
Fill pen holder & C & 47 & 15 & 20 \\
Fill egg holder & C+N & 12 & 10 & 20 \\
Organize table & C+N & 0 & 15 & 9 \\
Play stacking toy & C+N & 0 & 20 & 10 \\
Make kong & C+N & 0 & 10 & 10 \\
\addlinespace[3pt]
\multicolumn{4}{@{}l}{\textbf{Memory}} & \textbf{94}\\
Cover blocks & C & 0 & 15 & 18 \\
Match and pick from conveyor & C & 0 & 10 & 20 \\
Swap T & C & 0 & 5 & 18 \\
Press by number & C & 0 & 10 & 20 \\
Imitate sorting sequence & C & 0 & 20 & 8 \\
Swap blocks & C & 1 & 10 & 10 \\
\addlinespace[3pt]
\midrule
\multicolumn{4}{@{}l}{\textbf{Total scored layouts}} & \textbf{597}\\
\multicolumn{5}{@{}l}{\textbf{Additional task instructions:} absent for 19 tasks; present for 15 tasks.}\\
\bottomrule
\end{tabular*}
\end{table}

\subsection{Diagnostic studies}
\begin{table}[H]
\centering\small
\caption{Summary of diagnostic studies used in component and sensitivity analyses. Counts denote matched scenes evaluated once per condition. W: wrist guides; H: head guides; T: conditional triangulation.}
\label{tab:cohorts}
\begin{tabularx}{\linewidth}{@{}l c Y@{}}
\toprule
Study & Scenes & Comparison and scope \\
\midrule
Context allocation & 5 & J12/B12 vs.\ J18/B6 on Make Kong (all other settings fixed). \\
Six-demonstration grids & 5 each & Six demonstrations per task (30 rollouts each on Pen Holder and Charger). \\
Earlier vs.\ wrist-guided releases & 6 & Earlier release vs.\ Wrist-guided release (multiple release updates). \\
Early geometry study & 6 & W, WH, WHT (18 episodes, $J/B=12/12$). \\
Later head-projection study & 6 & WT vs.\ WHT (12 episodes, $J/B=12/12$). \\
Joint geometric extension & 5 & Wrist-guided release vs.\ added head guides and triangulation (Table~\ref{tab:joint_extension}). \\
Route tools & 10 & Shared base tools vs.\ base plus route preview and execution. \\
Demonstration choice & 12 & Demonstration 0 vs.\ one task-specific replacement. \\
Task information & 25 & Original and reduced inputs for MXI-RoboICL and Q0-Preview. \\
\bottomrule
\end{tabularx}
\end{table}

\FloatBarrier
\section{Core-Design and Tool Comparisons}\label{app:extended}
\subsection{Geometry studies}\label{app:geometry_extended}\label{app:pairs}
Figure~\ref{fig:wrist_versions_plot} gives all six earlier vs.\ wrist-guided release pairs. The early geometry study below compares W, WH, and WHT under one-shot J12/B12; the later head-projection study keeps triangulation and revised grasp--release guidance in both conditions. A separate experiment adds head guides and triangulation together. The triangulation interface also includes localization instructions and a response-selection setting.

\begin{table}[H]
\centering\small
\caption{Early geometry study (18 episodes; standard layouts, seed 0, J12/B12). W: wrist guides; WH: wrist and head guides; WHT: WH plus the triangulation interface. Queries and Qualified refer to WHT localization calls, each using zero motion steps.}
\label{tab:early_geometry}
\begin{tabularx}{\linewidth}{@{}Y c r r r r r@{}}
\toprule
Task & Layout & W & WH & WHT & Queries & Qualified \\
\midrule
Insert Tubes & L0 & 20 & 0 & 40 & 9 & 2 \\
 & L1 & 20 & 40 & 100 & 7 & 2 \\
Fill Pen Holder & L0 & 10 & 25 & 100 & 1 & 0 \\
 & L1 & 90 & 25 & 40 & 10 & 3 \\
Fill Egg Holder & L0 & 10 & 0 & 10 & 10 & 1 \\
 & L1 & 10 & 10 & 10 & 16 & 7 \\
\bottomrule
\end{tabularx}
\end{table}

\begin{table}[H]
\centering\small
\caption{Later head-projection study: all six matched scene pairs (standard variant, seed 0). Both conditions keep wrist guides and conditional triangulation.}
\label{tab:later_head}
\begin{tabularx}{\linewidth}{@{}Y c r r@{}}
\toprule
Task & Layout & Head off & Head on \\
\midrule
Insert Tubes & L0 & 40 & 100 \\
Insert Tubes & L1 & 20 & 100 \\
Fill Pen Holder & L0 & 10 & 40 \\
Fill Pen Holder & L1 & 25 & 40 \\
Fill Egg Holder & L0 & 0 & 25 \\
Fill Egg Holder & L1 & 10 & 25 \\
\bottomrule
\end{tabularx}\end{table}

\begin{table}[H]
\centering\small
\caption{Joint geometric extension (seed 0): \emph{Wrist-guided release} vs.\ extended configuration adding head guides and conditional triangulation together.}
\label{tab:joint_extension}
\begin{tabularx}{\linewidth}{@{}Y l r r@{}}
\toprule
Task & Scene & \shortstack{Wrist-guided\\release} & \shortstack{+ Head guides\\+ Triangulation} \\
\midrule
Insert Tubes & Standard L0 & 100 & 100 \\
Insert Tubes & Standard L1 & 100 & 40 \\
Push T & Standard L0 & 0 & 100 \\
Push T & Standard L1 & 100 & 100 \\
Push T & Random L1 & 0 & 100 \\
\bottomrule
\end{tabularx}\end{table}

\subsection{Example two-view localization query}\label{app:input_details}
\begin{figure}[!htbp]
\centering\includegraphics[width=\linewidth]{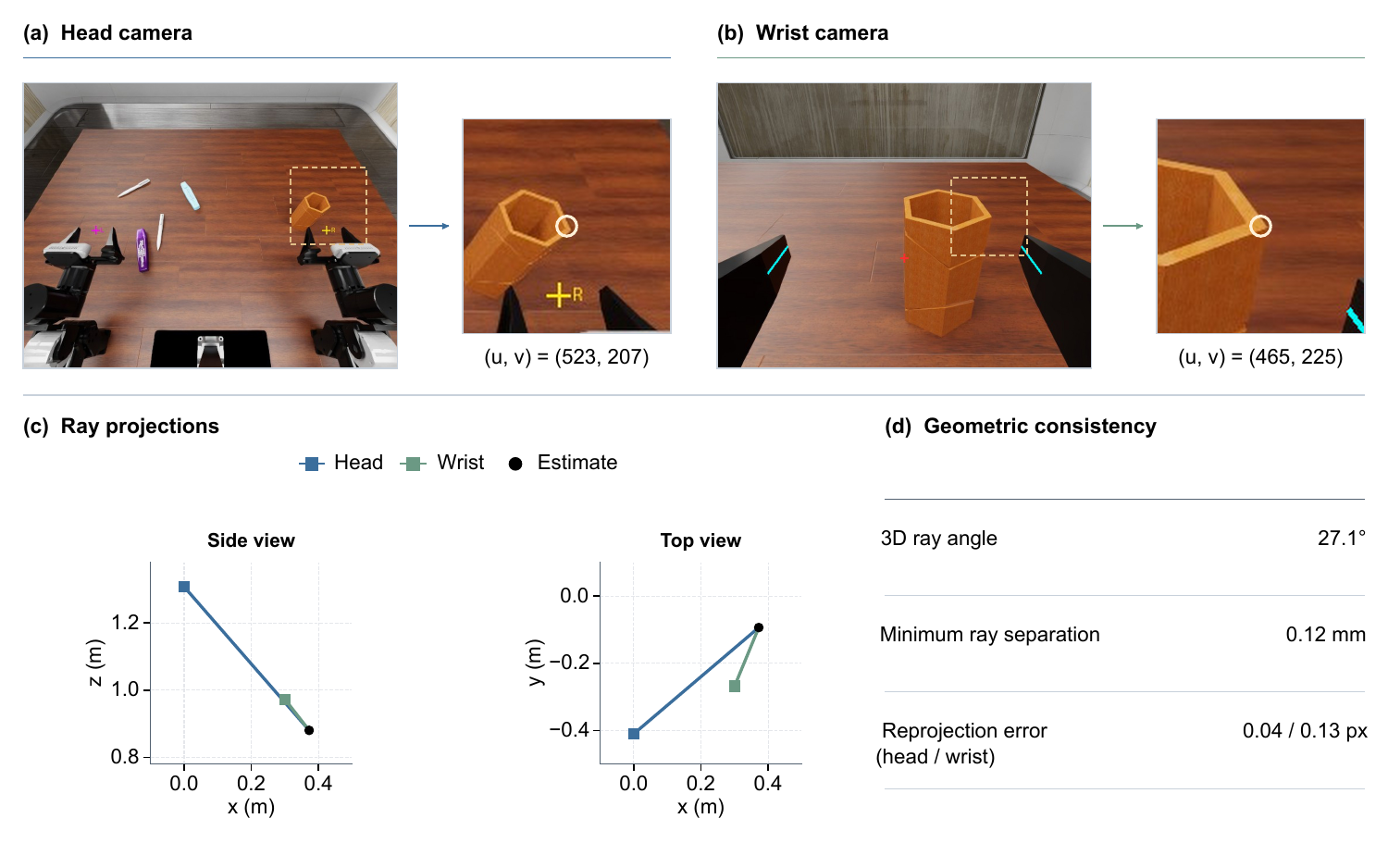}
\caption{\textbf{Example two-view localization query (Fill Pen Holder L1, observation 0).} (a--b)~Model-selected pixels in head and right-wrist views with enlarged crops (dashed rectangles and circles are reader annotations). (c)~Side ($x$--$z$) and top ($x$--$y$) projections of the camera rays and reconstructed point, with equal axis scales. (d)~Geometric consistency diagnostics, including the three-dimensional ray angle of $27.1^\circ$.}
\label{fig:triangulation_example}
\end{figure}

Figure~\ref{fig:triangulation_example} records a two-view query at observation 0 of Fill Pen Holder L1: the selected rim point passes geometric checks with a $27.1^\circ$ ray angle, 0.12~mm ray separation, and 0.04/0.13~px reprojection errors.

\FloatBarrier
\clearpage
\section{Demonstration Sensitivity}
\begingroup
\setlength{\intextsep}{6pt}
\subsection{Paired demonstration replacement}\label{app:demo_extended}
With policy and task prompts fixed, Demonstration 0 is replaced by Demo 37 for Pack Objects into Box, Demo 91 for Hang Mugs, and Demo 84 for Sweep Blocks. Of 40 rollouts, 30 return numerical scores. Twenty-four form 12 matched pairs (Table~\ref{tab:demo_pairs}); six have no scored counterpart, and ten return no numerical score.

\begin{table}[H]
\centering\small
\caption{Complete demonstration-replacement pairs (seed 0).}
\label{tab:demo_pairs}
\begin{tabular}{@{}l l c r r@{}}
\toprule
Task & Variant & Layout & Demo 0 & Replacement \\
\midrule
Hang Mugs & Random & L20 & 40 & 0 \\
Hang Mugs & Random & L21 & 15 & 40 \\
Hang Mugs & Random & L23 & 15 & 0 \\
Hang Mugs & Random & L24 & 15 & 40 \\
Pack Objects into Box & Random & L25 & 0 & 100 \\
Pack Objects into Box & Random & L27 & 10 & 100 \\
Pack Objects into Box & Random & L28 & 0 & 25 \\
Pack Objects into Box & Standard & L31 & 25 & 50 \\
Pack Objects into Box & Standard & L32 & 25 & 25 \\
Pack Objects into Box & Standard & L34 & 50 & 25 \\
Sweep Blocks & Random & L21 & 0 & 0 \\
Sweep Blocks & Random & L24 & 100 & 0 \\
\bottomrule
\end{tabular}
\end{table}

\subsection{Six-demonstration grids}\label{app:demo_grids}
Both grids evaluate six demonstrations once each across standard layouts L0--L4 (seed 0, J18/B6, GPT-6 Astra; $H=15$ for Fill Pen Holder and $H=5$ for Plug in Charger). The Pen Holder grid appears in Figure~\ref{fig:server_demo}. For Charger, tied 60-point means mask complementary successes: Demo 0 solves L1, L3, and L4, while Demos 94 and 98 solve L0, L2, and L4.

\begin{figure}[H]
\centering\includegraphics[width=0.86\linewidth]{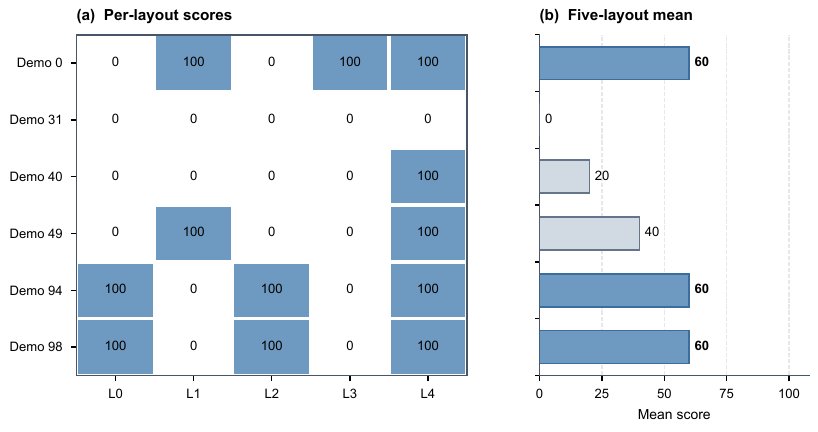}
\caption{\textbf{Plug in Charger six-demonstration grid across five layouts.} Each cell reports a single rollout score; tied 60-point means correspond to complementary sets of solved layouts.}
\label{fig:server_charger}
\end{figure}
\endgroup

\FloatBarrier
\clearpage
\section{Sensitivity to Task Information}\label{app:information_extended}
\subsection{Experimental setup and results}\label{sec:scoring_dependence}
We tested earlier versions of MXI-RoboICL and Q0-Preview with GPT-6 Astra on 25 matched scenes across five tasks. Each agent ran once per scene with its original inputs and once with reduced inputs. We kept the task goals, scoring rules, and robot calibration fixed.

For MXI-RoboICL, we removed the scoring tables and restated the task requirements in prose. For Q0-Preview, we removed numerical tolerances for task completion, checks on whether the arms had returned to their home poses, and preset scene measurements such as table height.

For Build Tower and Fasten Screws, we first selected six scenes where Q0-Preview scored lower with reduced inputs, then added the remaining eight. Mean changes for MXI-RoboICL and Q0-Preview were $+18.3$ and $-41.7$ points in the first six scenes and $+23.8$ and $+25.0$ in the other eight.

\begin{figure}[H]
\centering\includegraphics[width=0.90\linewidth]{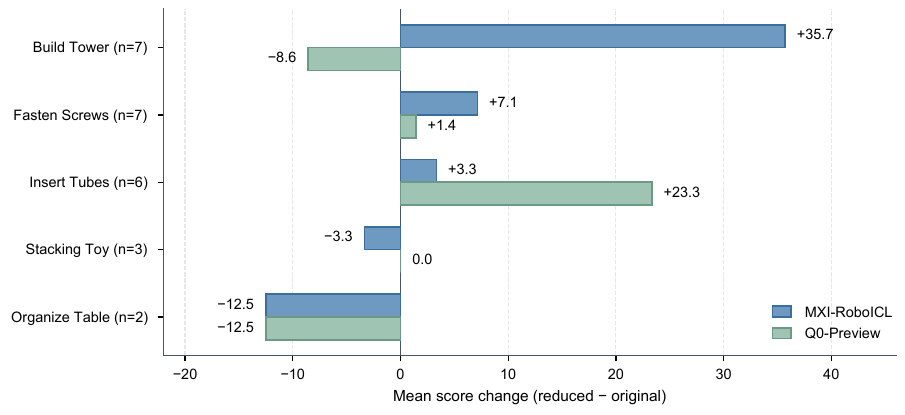}
\caption{\textbf{Mean change in progress score by task.} Each bar averages the paired score changes (reduced minus original) for one agent over $n$ scenes using Eq.~\eqref{eq:paired_score_change}. Table~\ref{tab:information_pairs} lists the individual scores.}
\label{fig:information_highlights}
\end{figure}

Across all 25 scenes, the mean score rose from 65.6 to 77.0 for MXI-RoboICL ($+11.4$ points) and from 56.2 to 58.8 for Q0-Preview ($+2.6$ points). Most of the gain for MXI-RoboICL came from Build Tower, where its mean rose from 64.3 to 100.0 and Q0-Preview's fell from 67.1 to 58.6 (Figure~\ref{fig:information_highlights}). Across the other 18 scenes, MXI-RoboICL gained 1.9 points on average.

On Insert Tubes, MXI-RoboICL's mean rose from 76.7 to 80.0 and Q0-Preview's from 43.3 to 66.7. For MXI-RoboICL, gains of 20 and 60 points at seed~0 offset a 60-point loss at seed~1. On Organize Table, both agents lost 12.5 points on average.

\FloatBarrier
\subsection{Complete paired results}
\begin{table}[H]
\centering\small
\caption{Paired scores for all 25 scenes. Task, seed, and layout identify each scene. For each agent, $\Delta$ is the score with reduced inputs minus the original score.}\label{tab:information_pairs}
\setlength{\tabcolsep}{5pt}\renewcommand{\arraystretch}{1.02}
\begin{tabularx}{\linewidth}{@{}Y c *{6}{r}@{}}\toprule
& & \multicolumn{3}{c}{MXI-RoboICL} & \multicolumn{3}{c}{Q0-Preview}\\
\cmidrule(lr){3-5}\cmidrule(lr){6-8}
Task & Seed / layout & Original & Reduced & $\Delta$ & Original & Reduced & $\Delta$\\\midrule
Build Tower & 0 / L0 & 100 & 100 & $0$ & 100 & 100 & $0$ \\
 & 0 / L1 & 30 & 100 & $+70$ & 100 & 100 & $0$ \\
 & 0 / L2 & 100 & 100 & $0$ & 30 & 100 & $+70$ \\
 & 1 / L0 & 100 & 100 & $0$ & 10 & 0 & $-10$ \\
 & 1 / L1 & 10 & 100 & $+90$ & 30 & 10 & $-20$ \\
 & 2 / L0 & 100 & 100 & $0$ & 100 & 0 & $-100$ \\
 & 2 / L1 & 10 & 100 & $+90$ & 100 & 100 & $0$ \\
\addlinespace[4pt]
Fasten Screws & 0 / L0 & 20 & 100 & $+80$ & 50 & 100 & $+50$ \\
 & 0 / L1 & 100 & 20 & $-80$ & 50 & 0 & $-50$ \\
 & 0 / L2 & 100 & 50 & $-50$ & 0 & 50 & $+50$ \\
 & 1 / L0 & 100 & 100 & $0$ & 100 & 100 & $0$ \\
 & 1 / L1 & 50 & 100 & $+50$ & 100 & 50 & $-50$ \\
 & 2 / L0 & 20 & 20 & $0$ & 20 & 50 & $+30$ \\
 & 2 / L1 & 50 & 100 & $+50$ & 20 & 0 & $-20$ \\
\addlinespace[4pt]
Insert Tubes & 0 / L0 & 20 & 40 & $+20$ & 100 & 100 & $0$ \\
 & 0 / L1 & 100 & 100 & $0$ & 40 & 40 & $0$ \\
 & 0 / L2 & 40 & 100 & $+60$ & 40 & 100 & $+60$ \\
 & 1 / L0 & 100 & 100 & $0$ & 20 & 40 & $+20$ \\
 & 1 / L1 & 100 & 40 & $-60$ & 40 & 100 & $+60$ \\
 & 1 / L2 & 100 & 100 & $0$ & 20 & 20 & $0$ \\
\addlinespace[4pt]
Stacking Toy & 0 / L0 & 30 & 10 & $-20$ & 100 & 100 & $0$ \\
 & 0 / L1 & 30 & 60 & $+30$ & 30 & 30 & $0$ \\
 & 0 / L2 & 30 & 10 & $-20$ & 30 & 30 & $0$ \\
\addlinespace[4pt]
Organize Table & 0 / L0 & 100 & 100 & $0$ & 75 & 100 & $+25$ \\
 & 0 / L1 & 100 & 75 & $-25$ & 100 & 50 & $-50$ \\
\bottomrule
\end{tabularx}
\end{table}

\end{document}